\documentclass[10pt,twocolumn]{article}
\usepackage[letterpaper,top=0.85in,bottom=0.9in,left=0.75in,right=0.75in,columnsep=0.28in]{geometry}
\usepackage[T1]{fontenc}
\usepackage{lmodern,microtype,amsmath,amssymb,amsthm,mathtools,booktabs,graphicx,xcolor}
\usepackage[numbers,sort&compress]{natbib}
\usepackage[font=small,labelfont=bf]{caption}
\usepackage[hidelinks]{hyperref}
\hypersetup{pdftitle={Action-Conditioned Visual Prediction on a Product of Spheres},pdfauthor={Youyan Chen and Hangxin Chen}}
\newtheorem{prop}{Proposition}
\newtheorem{cor}{Corollary}
\newcommand{\unit}{\mathcal N}
\newcommand{\E}{\mathbb E}
\newcommand{\fig}[3]{\begin{figure*}[t]\centering\includegraphics[width=6.75in]{figures/#1.pdf}\caption{#2}\label{#3}\end{figure*}}

\renewcommand{\textfraction}{.09}
\title{Action-Conditioned Visual Prediction on a Product of Spheres}
\author{
  Youyan Chen\\
  Nanjing University\\
  \texttt{201830084@smail.nju.edu.cn}
  \and
  Hangxin Chen\\
  Independent Researcher\\
  \texttt{hangxin.academic@gmail.com}
}
\date{}
\begin{document}
\maketitle
\begin{abstract}
Does a higher cosine similarity to an observed outcome imply better retrieval of that outcome? We investigate this question with Product-Sphere Tangent Updates (PSTU), which represent a visual state as eight 64-dimensional unit vectors and predict a tangent direction and step length for each block. For a fixed direction, we derive the cosine-optimal step and characterize when matching the target displacement is worse than copying the initial state. We train on 24,576 AURORA transitions and evaluate on 2,400 held-out transitions using two frozen reference spaces. In SigLIP, target recall at one is 55.1\% for projected copy, 56.7\% for PSTU, and 57.2\% for a byte-conditioned variant with early text alignment and no learned vocabulary table. In \mbox{DINOv2}, PSTU reaches 36.9\%, compared with 44.4\% for projected copy. Nevertheless, PSTU improves target cosine over its own decoded input on 82.0\% of query--seed pairs. These pairs account for 73.2\% of the gross recall loss relative to projected copy. Without text alignment, byte conditioning trails learned subword embeddings by 6.5 percentage points on eight-way \mbox{DINOv2} inverse action retrieval. The results distinguish progress toward a target in feature space from instance retrieval and instruction discrimination.
\end{abstract}

\section{Introduction}
Consider a photograph of a person reaching across a bed. A second photograph taken a moment later may show a different object in the person's hand but much the same room. A predictor that returns the first frame can identify the second among photographs of other rooms. It has no way to distinguish two instructions issued in the same room. Conversely, a predictor that responds to the instruction may discard just enough detail about the room to lose the match.

The distinction matters for evaluating predictive representations. In a normalized feature space one can measure the angle between the prediction and the observed outcome, rank the outcome among alternatives, or hold the outcome fixed and rank instructions. A change in one score need not have the same sign as a change in either of the others. Even the choice of feature space can reverse the ordering of two predictors.

We predict one state per image--instruction pair in AURORA \citep{aurora} and fit linear readouts into two frozen spaces. Neither reference is independent of development. SigLIP \citep{siglip} initializes visual weights and supplies the anchor, inverse distractor similarities and text alignment targets. \mbox{DINOv2} \citep{dino} does not enter training losses but does enter development selection. Comparing the two spaces holds the prediction and gallery identities fixed.

Our model separates two decisions: which way to move and how far. The distinction has a simple consequence. Suppose that an oracle supplies the exact distance to the target but the estimated direction is noisy. Taking the full distance can be worse than staying still. We derive the optimal shrinkage for a given directional error and show what is lost by imposing one angle on several blocks. The result concerns a cosine in the prediction space. It makes no claim about ranks after decoding.

The experiments put this qualification to a direct test. We separate recovered from lost recall mass query by query, then ask how much of the loss occurs where the model's own target cosine rises. We also compare a pretrained action encoder with two small encoders trained from scratch and examine an early text-alignment loss for bytes. The strongest results depend on the task: a low-rank update outperforms PSTU on inverse action retrieval, while copying wins on \mbox{DINOv2} instance retrieval. Same-origin assignment provides little evidence that the model identifies which of two observed outcomes belongs to which instruction.

\section{Related Work}
\paragraph{Prediction in feature space.}
Latent dynamics models compress observations before forecasting their evolution \citep{world}. Contrastive predictive coding discriminates future observations from negatives \citep{cpc}. Image and video joint-embedding predictors instead predict representations of omitted regions \citep{ijepa,vjepa}, in contrast to reconstructing masked pixels \citep{mae}. Latent world models can also support planning \citep{lecun2022path}. DINO-WM plans with pretrained patch features \citep{zhou2025dinowm}, while V-JEPA 2 learns action-conditioned dynamics after video pretraining \citep{assran2025vjepa2}. In sensor-to-action driving, MOJITO argues that compressing observations into a one-way bottleneck discards fine-grained detail and instead couples visual and action tokens through joint attention \citep{cheng2026mojito}; in conditional video generation, MoCa uses persistent vision--language features to preserve object identity while disentangling object motion \citep{cheng2026moca}. Here we retain a compact product-sphere state and evaluate a supplied instruction against an observed endpoint rather than generate frames or search for a sequence of actions. The examples do not establish what would have happened under a different action. This limits the interpretation of training negatives and motivates a separate test with multiple observed branches.

\paragraph{Targets and comparison spaces.}
Momentum encoders provide slowly varying keys or regression targets \citep{moco,byol}. Here a momentum encoder supplies both ends of a change vector, while an online encoder supplies one pair in a scene discrimination loss. Unlike VICReg's explicit variance and covariance penalties \citep{bardes2022vicreg}, our rank checks filter development candidates without contributing gradients. Visual transformers \citep{vit} trained with image--text supervision \citep{clip,siglip} and visual self-supervision \citep{dino} offer distinct coordinates for evaluation. We keep their reference features fixed even when the predictor adapts the last visual layers. Alignment on a hypersphere and the distribution of other points on that sphere enter contrastive learning differently \citep{alignment}; our retrieval analysis concerns the finite set of competing targets for each query.

\paragraph{Input and output discretization.}
Subword segmentation \citep{sentence} assigns familiar strings short representations. Character and byte encoders trade lookup tables for longer sequences and often downsample before contextualization \citep{canine,char,byt5}. The Byte Latent Transformer groups bytes into variable-length patches \citep{pagnoni2025blt}. We instead pool fixed windows after convolving analytic byte features. Teacher supervision \citep{distill} need not be present at inference. On the output side, product quantization \citep{pq} partitions a vector into separately coded parts. Discrete visual dictionaries also support generative prediction \citep{vq,vqgan}. Our continuous blocks share the partition, but their values need not be dictionary entries. We compare two implemented systems rather than estimate an isolated effect of discretization.

\section{Predicting Visual Change on Product Spheres}
\subsection{State space}
Write $(x,a,y)$ for an image, instruction and observed endpoint. Vectors are columns. Let $\unit(u)=u/\|u\|$ for nonzero $u$ and $\unit(0)=0$. With $H=8$, $d=64$ and $\mathcal Z=(\mathbb S^{d-1})^H$, define for any $u\in\mathcal Z$
\begin{equation}
 \bar u=H^{-1/2}[u_1;\ldots;u_H]\in\mathbb S^{Hd-1}.
\end{equation}
The analysis uses exact normalization for nonzero vectors; the implementation clamps the denominator below at $10^{-7}$ for numerical stability. Thus $\bar z^\top\bar g=H^{-1}\sum_{j=1}^H z_j^\top g_j$ under exact normalization. The blocks have equal weight but need not be independent.

We cache ten SigLIP base vision layers ($16\times16$ patches, $224\times224$ inputs). The upper layers yield a pooled feature $f$ and patch features. Each learned query $j\in\{1,\ldots,H\}$ pools the patches into $f_j$. The visual readout is
\begin{equation}
 z_j=\unit\big((W_{0j}+D_j)(f+m_j f_j)\big).
\end{equation}
Here $W_{0j},D_j\in\mathbb R^{64\times768}$ and $m_j\in\mathbb R$ is a learnable scalar initialized to zero. The stacked $W_0$ has fixed orthonormal rows; $D$ starts at zero. A second path pools the patch grid to $4\times4$ and projects it to 16 memory tokens of width 512. This memory is available to the transition but not to the evaluation readout.

\subsection{Direction and step gates}
The predictor concatenates the memory, one flattened state, eight pooled instruction tokens, a global instruction token and a prediction query. It normalizes each token before adding modality and position embeddings. Four pre-normalized transformer layers \citep{attention} use eight heads, causal attention, a fourfold feed-forward expansion and GELU activations. The last query can attend to every preceding token. Let $h$ be its normalized output and $o_j$ block $j$ of an affine readout. For any unit $u$ let $\Pi_u=I-uu^\top$. Set
\begin{align}
 v_j&=\unit(\Pi_{z_j}o_j),\\
 s_j&=0.6\,\sigma(w_j^\top h+b_j),\\
 p_j&=\unit(z_j+s_jv_j).
\end{align}
Zero gate weights and $b_j=\log(0.05/0.55)$ give $s_j=0.05$ initially. The gate predicts a tangent length, not an angle. For nonzero $v_j$,
\begin{equation}
 p_j=\cos\alpha_j\,z_j+\sin\alpha_j\,v_j,\quad
 \alpha_j=\arctan s_j .
\end{equation}
The largest attainable angle in the closure is $\arctan(0.6)$ radians. A vanishing tangent leaves the state unchanged. This spherical retraction \citep{absil2008optimization} traces a great circle with a bounded angular step.

\fig{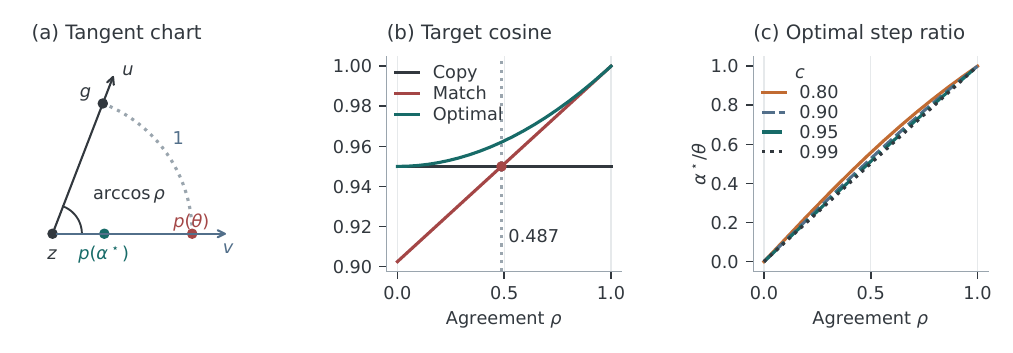}{Step choice for a fixed direction. (a) Scaled chart $\log_z(\cdot)/\theta$ at $z$; the dotted arc marks equal angular displacement from $z$. (b) At $c=0.95$, a matched step beats copying only to the right of the dotted line. (c) Optimal fraction of the target angle for four values of $c$. The curves describe unrestricted angles, before the gate cap.}{fig:step}
\subsection{What does a correct step require?}
Suppress the block index. Let $g=cz+\sin\theta\,u$, with $c=\cos\theta$, $0<\theta<\pi/2$, and $u$ a unit tangent. The agreement of a proposed unit tangent $v$ with the true one is $\rho=u^\top v$. For $p(\alpha)=\cos\alpha\,z+\sin\alpha\,v$, the target cosine is
\begin{equation}
 F(\alpha)=c\cos\alpha+\rho\sin\theta\sin\alpha .
\end{equation}
\begin{prop}\label{prop:step}
For $0\leq\rho\leq1$, matching the target angle strictly improves on copying if and only if $\rho>c/(1+c)$. The unique maximizer on $[0,\pi/2]$ is
\begin{align}
 \alpha^\star&=\arctan(\rho\tan\theta),\\
 F(\alpha^\star)&=\sqrt{c^2+(1-c^2)\rho^2}.
\end{align}
It lies in $[0,\theta]$ and strictly improves on copying whenever $\rho>0$.
\end{prop}
\begin{proof}
Substitution gives $F(0)=c$ and $F(\theta)=c^2+(1-c^2)\rho$. Their difference in the order match minus copy factors as
\[
 (1-c)\big((1+c)\rho-c\big).
\]
The first factor is positive. For the maximum, take the inner product of $(\cos\alpha,\sin\alpha)$ with $q=(c,\rho\sin\theta)$. Equality in the Cauchy--Schwarz bound requires the former to equal $q/\|q\|$. Since $c>0$ and the second coordinate is nonnegative, this direction is feasible and unique. Its slope is $\rho\tan\theta$, at most $\tan\theta$. Finally $\|q\|^2-c^2=\rho^2\sin^2\theta$, which proves the strict claim.
\end{proof}

If $\rho<0$, copying maximizes the score over nonnegative acute steps. A smaller upper bound clips the optimum because $F$ decreases after its maximum. At $c=0.95$ and $\rho=0.2$, the matched cosine is $0.9220$, below $0.9500$ for copy. A step of $0.0656$ radians instead of $0.3176$ gives $0.9521$. The small size of this gain is instructive: an imperfect direction may be useful yet leave very little room for improvement (Figure~\ref{fig:step}).

\begin{cor}\label{cor:gate}
Under the assumptions of Proposition~\ref{prop:step} in every block, optimal separate angles weakly dominate an optimal shared angle in flattened cosine. Equality holds exactly when all optimal angles coincide.
\end{cor}
\begin{proof}
For $q_j=(c_j,\rho_j\sin\theta_j)$ the two optima are
\begin{equation}
 \frac1H\sum_j\|q_j\|\ \geq\
 \frac1H\left\|\sum_j q_j\right\|.
\end{equation}
The right side follows by maximizing the common unit direction against the sum. Equality in the triangle inequality requires parallel vectors on the same ray, since all first coordinates are positive.
\end{proof}
With a cap the weak inequality follows by inclusion of feasible sets, but different unconstrained angles can clip to the same value. Neither result asserts that fitted gates estimate the oracle angles. Appendix~\ref{app:conditional} gives the corresponding conditional decision.

\subsection{Training objective}
Let $z,p\in\mathcal Z$ be the online start and prediction, $b,g\in\mathcal Z$ the momentum start and endpoint, and $y^+\in\mathcal Z$ the online endpoint. The auxiliary directions use the flattened states:
\begin{equation}
 \delta=\unit(\Pi_{\bar z}\bar p),\qquad
 t=\unit(\Pi_{\bar b}\bar g).
\end{equation}
We compare these directions in ambient space without parallel transport. The active set is $A=\{i:\|\bar g_i-\bar b_i\|_2>0.02\}$, where $i$ indexes batch rows. For each row we select up to three distinct other instruction IDs by global action cosine, using the first occurrence of each ID. Rerunning the transition at the same start gives $\bar p^-_k$ and $\delta^-_k=\unit(\Pi_{\bar z}\bar p^-_k)$ for valid alternatives $k$ only. Padding is excluded. Let $V$ contain active rows with at least one alternative. An empty masked mean is zero.

Define $\ell_\tau(s;S)=\log(1+\sum_{r\in S}\exp(\tau(r-s)))$ for a positive score against a multiset of negatives. With row indices implicit, set
\begin{align}
 L_{\rm end}&=\E[1-\bar p^\top\bar g],\quad
 L_{\rm dir}=\E_A[1-\delta^\top t],\\
 L_{\rm alt}&=\E_V\ell_8(\delta^\top t;\{(\delta^-_k)^\top t\}_k),\\
 L_{\rm hard}&=\E_V\,{\rm softplus}\big(20\max_k
 ((\bar p^-_k)^\top\bar g-\bar p^\top\bar g)\big).
\end{align}
Let $J_i$ contain active rows differing from $i$ in both component and instruction ID. Then
\begin{equation}
 L_{\rm cross}=\E_{i\in A}\ell_8(\delta_i^\top t_i;\{\delta_i^\top t_l:l\in J_i\}).
\end{equation}
For batches $U,V'$ of column vectors, $C(U,V')$ averages row and column cross-entropies of the matrix with entries $14U_i^\top V'_l$, retaining the diagonal and off-diagonal pairs from different components. The anchor $L_0$ averages cosine distance between $\bar z$ and the flattened, block-normalized $W_0$ projection of the frozen SigLIP start. The visual objective is
\begin{equation}\label{eq:loss}
\begin{aligned}
 L={}&L_{\rm end}+0.45L_{\rm dir}+0.30L_{\rm alt}\\
 &+0.15L_{\rm cross}+0.08L_{\rm hard}+0.15L_0\\
 &+0.18C(\bar z,\bar y^+)+0.07C(\bar p,\bar g).
\end{aligned}
\end{equation}
PSTU-M replaces $\bar y^+$ by $\bar g$ only in the first scene term. Both models retain momentum regression and direction targets. Alternative instructions are training negatives, not annotated impossible outcomes.

\subsection{Byte inputs and alignment}
The pretrained path caches the first ten text layers and adapts the upper layers. The two smaller encoders use the same four-layer width-256 transformer and sinusoidal positions. Subword learns a new embedding for each of the 32,000 IDs from the existing tokenizer; it does not relearn the segmentation. Byte and PSTU-B take up to 256 UTF-8 bytes. For byte $b$ let $b_k$ denote bit $k$ from the least significant end and $\omega_k=2^k\pi/128$. In feature-group order,
\begin{equation}
\begin{aligned}
 \phi(b)=\big[&(2b_k-1)_{k=0}^7;\;(\sin(\omega_k b))_{k=0}^7;\\
 &(\cos(\omega_k b))_{k=0}^7\big]\in\mathbb R^{24}.
\end{aligned}
\end{equation}
Convolutions of widths 3, 7 and 15 produce 80, 80 and 96 channels respectively. After GELU, masked means over groups of four positions give at most 64 inputs. Padding is excluded from the means. Eight attention queries and a projected global mean supply the predictor tokens.

For PSTU-B only, let $a_b$ be the unit global byte representation and $e$ the frozen SigLIP text feature. At zero-based step $i$ of $N$ the added loss is
\begin{equation}
 (1-i/(0.4N))_+\,\E[1-a_b^\top\unit(W e)].
\end{equation}
Here $W=\operatorname{sg}(W_0+D)$ is the stacked $512\times768$ visual projection with gradients stopped, and $\unit(We)$ normalizes in $\mathbb R^{512}$. The teacher is absent at inference. Zero vocabulary parameters therefore means no learned lookup in the deployed action path, not independence from pretrained language supervision.

\section{Experimental Protocol}
\subsection{Data and split}
We use the Action Genome (AG), MagicBrush and Kubric-Edit portions of AURORA \citep{aurora,ag,magic,kubric}. These combine human activities, instructed image edits and simulated changes. An example is an edge between two images. We join rows that share either image in either role or a recorded video ID, then assign whole connected components. This prevents a training endpoint from returning as a test input. We also remove groups with near-duplicate images across partitions. The audit finds zero cross-split intersections for components, image digests, recorded videos and perceptual hashes within Hamming distance two.

\begin{table}[t]
\centering\small
\caption{Transitions after component assignment. Development selection uses stratified subsets of the first two numeric columns.}\label{tab:split}
\begin{tabular*}{\columnwidth}{@{\extracolsep{\fill}}lrrr@{}}
\toprule
Source & Train & Dev & Test\\
\midrule
Action Genome & 5120 & 350 & 500\\
MagicBrush & 4096 & 350 & 500\\
Kubric-Edit & 15360 & 900 & 1400\\
Total & 24576 & 1600 & 2400\\
\bottomrule
\end{tabular*}

\end{table}

The test allocation favors components with branches and short paths before filling the source quotas in Table~\ref{tab:split}. This creates opportunities for assignment and rollout tests but changes the distribution of scenes. In particular, the 2,400 test observations are not 2,400 independent draws. We give the shard list and cluster sizes in Appendix~\ref{app:split}.

\subsection{Optimization and controls}
We use AdamW \citep{adam} with weight decay 0.02, batch size 128, bfloat16 autocasting, gradient norm clipping at 1, linear warm-up over the first 5\% of updates and cosine decay thereafter. Peak rates are $2\times10^{-5}$ for the visual and pretrained action modules, $6\times10^{-4}$ for the smaller action encoders and $3\times10^{-4}$ for the predictor. Momentum-only regression uses the predictor rate for its visual module. After each step we update the target encoder by exponential averaging with a cosine increase in retention from 0.985 to 0.998.

The full comparison uses seeds 17, 42 and 71 for each trained configuration. Eight epochs give 1,536 updates. The two unaligned small encoders train for ten epochs. AG only repeats shuffled passes over its 5,120 examples to match the number of presentations per epoch, not the number of distinct images. Its readout calibration also uses only that training pool. Projected copy (Copy) has one run at seed 17 and no optimization. Together these give 34 full evaluations.

Copy applies an untrained projection to the frozen pooled feature, normalizes all 512 entries jointly and uses a fitted ridge readout. Momentum regresses to a moving target with endpoint loss alone. Fixed enc. freezes the visual and action modules and fits an endpoint predictor. Sigmoid uses pairwise logistic discrimination, excluding other rows with matching component or instruction from its negatives.

Rank-16 forms $w=U(a)V(a)^\top z/4$ with 16 columns per factor and a single unit state $z$. It adds $\unit(w)$ to the prediction query and $w$ itself to the direction readout before tangent projection and an exponential map. None of these controls is an otherwise identical shared-gate version of PSTU.

\subsection{Development selection}
We subsample 3,500 training and 800 development examples approximately equally by source. All nine evaluations, including copy, use seed 42. Let $\Delta_D$ denote \mbox{DINOv2} directional cosine, $G_D$ the fraction of within-model cosine gains, $R_D$ target recall at one and $I_D$ inverse recall at one. The selection score is
\begin{equation}
 S=(5\Delta_D+G_D+R_D+I_D)/4 .
\end{equation}
Eligibility precedes score. We select a mechanism and an interface separately, combine them and compare the combination with the best single configuration. The combined online-pair and blockwise configuration was the only eligible candidate. Blockwise alone scored higher but missed the directional threshold. Appendix~\ref{app:dev} reports all candidates and gates. The full test is a comparison of the selected recipe with controls, not another selection round.

\subsection{Two frozen reference spaces}
The map $r$ returns a frozen unit vector in $\mathbb R^{768}$: the SigLIP pooled feature or \mbox{DINOv2} base class token. Frozen does not mean independent of model development: SigLIP informs training and both references enter selection. For each run, permute distinct training starts and endpoints with seed 17 and take up to 4,096 images. Store centered online encodings and reference vectors as rows of $Z\in\mathbb R^{n\times m}$ and $Y\in\mathbb R^{n\times768}$, where $n$ is the sample size and $m=512$. The uncentered feature means are column vectors $\mu_Z\in\mathbb R^m$ and $\mu_Y\in\mathbb R^{768}$. Fit in double precision:
\begin{align}
 W_r &= \left(Z^\top Z + 0.01\frac{n}{m}I_m\right)^{-1}Z^\top Y,\\
 D_r(u) &= \unit\!\left(W_r^\top(u-\mu_Z)+\mu_Y\right).
\end{align}
Here $W_r\in\mathbb R^{m\times768}$. The readout sees encoded images, not predicted transitions. For each test row let $P=D_r(\bar p)$, $B=D_r(\bar z)$, $X=r(x)$ and $Y'=r(y)$. In particular $B$ is neither the raw feature $X$ nor the prediction of the separately initialized Copy model.

\paragraph{Target retrieval.}
We score row $j$ by $P_i^\top Y'_j$ using all 2,400 endpoints, including repeated images. Source-specific scores restrict queries only. If $a$ entries strictly outrank the labeled target and $b$ entries tie it including itself, uniform tie breaking gives
\begin{align}
 R@k&=\min(1,\max(0,(k-a)/b)),\\
 {\rm RR}&=(H_{a+b}-H_a)/b,
\end{align}
where $H_j$ is a harmonic number and $H_0=0$. We average reciprocal rank to obtain MRR. For directional accuracy we average
\begin{equation}
 \unit(P-B)^\top\unit(Y'-X).
\end{equation}
The within-model gain indicator is $\mathbf1\{(P-B)^\top Y'>0\}$. The raw-start comparison substitutes $X$ for $B$; it includes the cost of decoding. Neither event implies the other. In \mbox{DINOv2}, nine PSTU and four PSTU-B query--seed pairs beat $X$ without beating $B$.

\paragraph{Inverse action.}
For each query, choose the seven nearest distinct other instruction IDs in its test source by frozen SigLIP text cosine. Apply all eight instructions at the same input. The score of candidate $a'$ is
\begin{equation}
 s(a')=D_r(\bar p(x,a'))^\top Y'.
\end{equation}
The same tie rule yields 12.5\% for an instruction-independent predictor. All test rows have enough candidates. Semantically interchangeable instructions may appear as negatives, and the difficulty depends on the text model used to select them.

\paragraph{Same-origin assignment.}
For rows $i,j$ sharing an input but differing in both instruction and endpoint, the difference between the labeled and exchanged sums is
\begin{equation}
 M_{ij}=(P_i-P_j)^\top(Y'_i-Y'_j).
\end{equation}
We average $\mathbf1\{M_{ij}>0\}+\frac12\mathbf1\{M_{ij}=0\}$. Any common additive prediction cancels. Unlike inverse retrieval, this comparison requires two observed futures rather than seven unobserved alternatives.

\subsection{Uncertainty and multiplicity}
For each \mbox{DINOv2} measure we first average contributions across available seeds at each row or pair. We subtract matched contributions before resampling. If $s_c$ and $n_c$ are the sum and size of component $c$, each bootstrap draw samples as many components with replacement as there are distinct components and returns $\sum_c w_cs_c/\sum_c w_cn_c$, where $w_c$ is its multiplicity. This preserves row weighting rather than giving each scene equal weight in the estimate.

We use 10,000 draws with seed 17 and percentile limits at 2.5 and 97.5\% \citep{bootstrap}. For observed effect $e$ and draws $e_b$ the centered two-sided probability is
\begin{equation}
 p=\frac{1+\sum_b\mathbf1\{|e_b-e|\geq |e|\}}{10001}.
\end{equation}
Holm adjustment \citep{holm} covers all 66 tests jointly. We do not adjust the interval endpoints. The draws condition on the fitted models, galleries and negative sets. They do not simulate new training seeds or reconstruct a new gallery. The SigLIP aggregates do not retain query-level scores for a corresponding paired analysis.

\begin{table*}[t]
\centering\small
\caption{Held-out results. The first eight measures use \mbox{DINOv2}; the last two use SigLIP. All except $\Delta_D$ are multiplied by 100. Gain compares target cosine to the model's decoded start, Raw to the frozen input feature. Inv. ranks eight actions. Swap uses 483 pairs. Values average runs, not logits.}\label{tab:main}
\begin{tabular*}{\textwidth}{@{\extracolsep{\fill}}lrrrrrrrrrr@{}}
\toprule
&\multicolumn{8}{c}{DINOv2}&\multicolumn{2}{c}{SigLIP}\\
\cmidrule(lr){2-9}\cmidrule(l){10-11}
Model & R@1 & R@5 & MRR & $\Delta_D$ & Gain & Raw & Inv. & Swap & R@1 & Inv.\\
\midrule
Copy & 44.4 & 68.8 & 56.0 & 0.0000 & 0.0 & 1.1 & 12.5 & 50.0 & 55.1 & 12.5\\
Momentum & 38.7 & 63.7 & 50.6 & 0.0278 & 46.0 & 2.0 & 13.0 & 48.8 & 55.5 & 14.6\\
Fixed enc. & 41.6 & 66.4 & 53.3 & 0.0543 & 81.1 & 1.6 & 14.5 & 51.6 & 55.9 & 16.9\\
Sigmoid & 42.3 & 62.5 & 52.2 & 0.0126 & 36.0 & 1.0 & 11.6 & 52.9 & 56.4 & 11.3\\
Rank-16 & 40.4 & 65.7 & 52.0 & 0.0413 & 45.6 & 1.0 & 20.1 & 46.9 & 57.3 & 23.8\\
PSTU & 36.9 & 62.1 & 48.8 & 0.0424 & 82.0 & 1.3 & 17.6 & 49.0 & 56.7 & 19.8\\
PSTU-B & 36.0 & 61.9 & 48.1 & 0.0385 & 90.1 & 1.4 & 15.1 & 52.7 & 57.2 & 19.0\\
Byte & 34.5 & 59.6 & 46.4 & 0.0223 & 89.0 & 1.3 & 13.0 & 48.4 & 56.9 & 14.4\\
Subword & 36.5 & 61.4 & 48.2 & 0.0499 & 80.7 & 1.4 & 19.5 & 53.0 & 57.7 & 21.3\\
PQ & 4.1 & 15.9 & 11.0 & 0.0274 & 8.2 & 0.7 & 12.2 & 50.3 & 13.5 & 12.6\\
AG only & 2.2 & 7.5 & 5.8 & 0.0056 & 18.4 & 0.1 & 11.2 & 48.4 & 52.4 & 12.8\\
PSTU-M & 33.9 & 58.8 & 45.9 & 0.0413 & 82.8 & 1.2 & 17.1 & 48.0 & 57.0 & 19.0\\
\bottomrule
\end{tabular*}

\end{table*}

\section{Results}
\subsection{The reference changes the ordering}
Table~\ref{tab:main} gives two answers to whether prediction improves on copying. In SigLIP, PSTU retrieves 56.7\% of targets at rank one, compared with 55.1\% for Copy. PSTU-B reaches 57.2\%, close to Rank-16 at 57.3\% and below Subword at 57.7\%. These small differences are descriptive. In \mbox{DINOv2}, Copy ranks first at 44.4\%. PSTU falls to 36.9\%, with a paired difference of $-7.48$ percentage points (95\% interval $[-9.06,-6.07]$). The deficit persists at rank five and in MRR. It cannot be attributed solely to the cutoff at rank one.

The controlled comparison is PSTU versus PSTU-M. Both use eight blocks and differ only in the online versus momentum endpoint of the first scene term in Eq.~\eqref{eq:loss}. \mbox{DINOv2} target recall is 36.89\% versus 33.85\%, a gain of 3.04 points (95\% interval $[2.38,3.75]$; Holm $p=0.0066$).

The ordering changes again for inverse action retrieval. Rank-16 scores 20.1\% in \mbox{DINOv2} and 23.8\% in SigLIP. PSTU scores 17.6\% and 19.8\%. Its \mbox{DINOv2} deficit to Rank-16 is 2.49 points (Holm $p=0.0084$). Fixed enc. has the highest mean directional cosine, 0.0543, yet identifies only 14.5\% of actions in \mbox{DINOv2}. A direction shared by many plausible instructions can help the average displacement score without distinguishing the correct instruction.

\fig{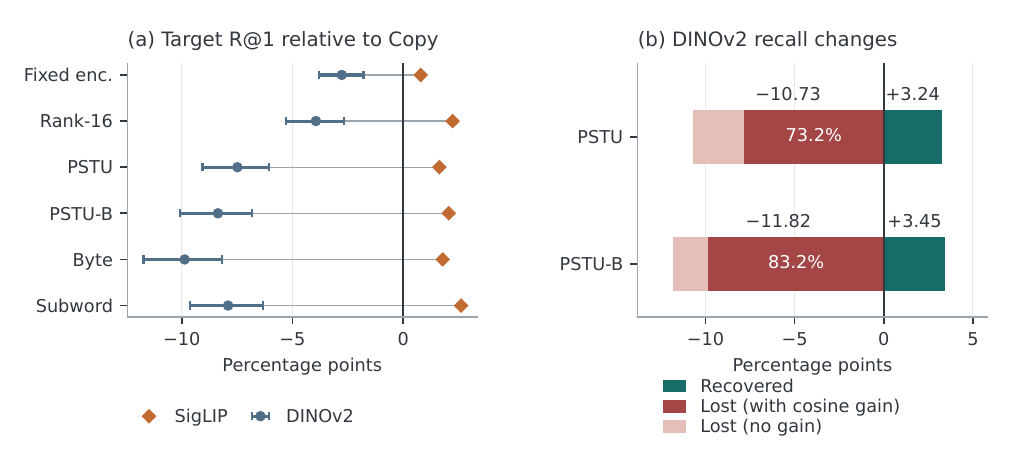}{(a) Differences from projected copy in the same reference space. Bars show paired 95\% component intervals for \mbox{DINOv2} only. Connecting lines join estimates, not confidence limits. (b) Positive and negative parts of the \mbox{DINOv2} recall difference, computed before averaging over queries and seeds. Dark red marks the share of loss on queries with increased cosine relative to the predictor's own decoded start.}{fig:reference}

\subsection{Why similarity gains can accompany retrieval losses}
There are two distinct comparisons behind the apparent contradiction in Figure~\ref{fig:reference}. First, PSTU improves \mbox{DINOv2} target cosine on 82.0\% of query--seed pairs relative to $B$, but on just 1.3\% relative to $X$. A decoded state can recover some of the similarity lost in encoding and calibration without matching the original reference feature. PSTU-B makes this distinction even sharper: the corresponding rates are 90.1\% and 1.4\%. Copy itself beats the raw start on 1.1\%, despite making no transition. A readout can change cosine even in the absence of an action.

Second, a rank depends on the competing scores. Against competitor $j$, the change in target margin from a common comparator $U_i$ is
\begin{equation}
 \Delta m_{ij}=(P_i-U_i)^\top(Y'_i-Y'_j).
\end{equation}
Set $U_i=B_i$ for the model's decoded input or $U_i=P_i^0$ for projected copy. A competitor can gain more than the target even when the target score rises.

\paragraph{A reversal with the same comparator.}
At zero-based test index $i=1069$ (component 26683), the archived raw-start indicator is one for seed-17 PSTU and zero for Copy. Thus
\[
 P_i^\top Y'_i>X_i^\top Y'_i\geq(P_i^0)^\top Y'_i .
\]
Yet Copy ranks the target first and PSTU second. PSTU-B also satisfies the inequality at seeds 42 and 71, ranking the target fifth and eleventh, respectively. This is one held-out query evaluated across runs. It proves that a reversal relative to Copy occurs, not how often it occurs.

We quantify the overlap in a post-hoc accounting. Let $r_{is}$ be the tie-aware top-one credit for query $i$ and seed $s$, $r_i^0$ the credit for Copy, and $G_{is}$ the within-model gain indicator. Define
\begin{align}
 A_{is}&=(r_{is}-r_i^0)_+,&
 L_{is}&=(r_i^0-r_{is})_+,\\
 q&=\frac{\sum_{is}G_{is}L_{is}}{\sum_{is}L_{is}} .
\end{align}
Taking positive parts before averaging avoids canceling recoveries and losses across seeds. The units are recall mass, not counts of unique photographs. A query tied for first can contribute a fraction of a unit.

PSTU recovers 3.24 points and loses 10.73. Its share $q$ is 73.22\% (95\% component-bootstrap interval: 69.24--77.08\%). PSTU-B recovers 3.45 and loses 11.82, with $q=83.20\%$ (79.89--86.43\%). We resample components jointly for numerator and denominator and recompute the ratio on each draw. These post-hoc descriptive intervals fall outside the 66-test Holm family. Both shares are below the unconditional gain rates. The overlap does not show that gains increase the risk of loss: recall uses Copy, whereas $G$ uses $B$. Testing whether the update displaced a correct match from its own decoded start would require ranks for $B$.

\subsection{Continuous versus coded outputs}
PQ fits eight spherical dictionaries of 256 entries apiece to distinct training targets by 25 assignment and centroid updates. It trains a classifier by cross-entropy on the nearest entry in each block and concatenates the winning codes at evaluation. Its byte input permits a comparison with Byte without an input lookup table in either model.

The gap is large: Byte retrieves 34.5\% of \mbox{DINOv2} targets and PQ retrieves 4.1\%. The paired difference is 30.45 points. In SigLIP the corresponding levels are 56.9\% and 13.5\%. PQ also has a positive directional cosine of 0.0274. Coarse movement in the correct direction is compatible with poor endpoint identification.

This comparison does not estimate a quantization penalty. PQ freezes the visual encoder, changes the transition network, trains fewer parameters, uses a different loss and runs for fewer epochs than Byte. Its readout is calibrated on visual states, not on predicted dictionary entries. An informative control would quantize the same trained continuous predictions at test time, then compare them with quantized true endpoints. The present runs do not supply that control.

\begin{table*}[t]
\centering\small
\caption{Action and output interfaces. Vocabulary and trainable counts are in millions. Vocabulary counts describe the nominal input table, including cached pretrained embeddings where applicable; they are not a subset to subtract from trainable counts. D and S denote \mbox{DINOv2} and SigLIP. Retrieval is in percent.}\label{tab:input}
\begin{tabular*}{\textwidth}{@{\extracolsep{\fill}}lrrrrrrr@{}}
\toprule
Model & Vocabulary & Trainable & Epochs & Target D & Target S & Inverse D & Inverse S\\
\midrule
PSTU & 24.576 & 50.119 & 8 & 36.9 & 56.7 & 17.6 & 19.8\\
PSTU-B & 0.000 & 38.298 & 8 & 36.0 & 57.2 & 15.1 & 19.0\\
Byte & 0.000 & 38.298 & 10 & 34.5 & 56.9 & 13.0 & 14.4\\
Subword & 8.192 & 46.436 & 10 & 36.5 & 57.7 & 19.5 & 21.3\\
PQ & 0.000 & 10.060 & 8 & 4.1 & 13.5 & 12.2 & 12.6\\
\bottomrule
\end{tabular*}

\end{table*}
\fig{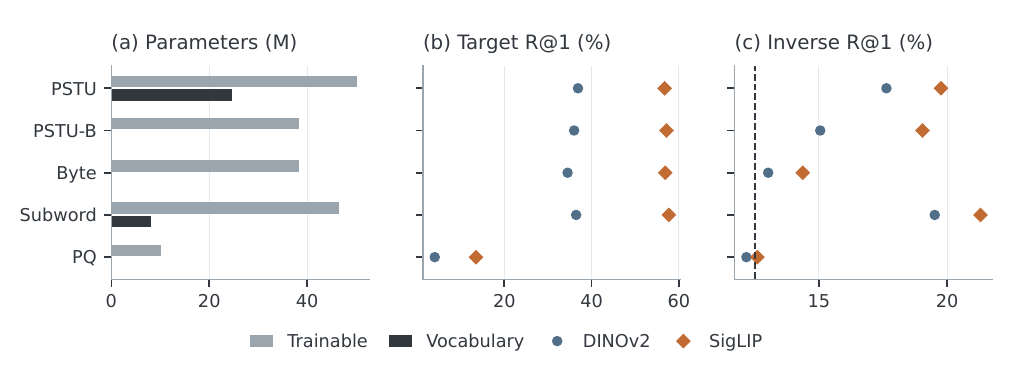}{PSTU uses pretrained subwords, PSTU-B aligned bytes, Byte unaligned bytes, Subword learned embeddings and PQ bytes with discrete outputs. Parameter bars are independent counts. The dashed line in (c) marks 12.5\% chance.}{fig:input}

\subsection{Vocabulary-free conditioning}
Table~\ref{tab:input} and Figure~\ref{fig:input} separate the size of a vocabulary table from total trainable capacity. The pretrained table represents 24.576 million scalars, but its lower-layer outputs are cached. Replacing this path with the byte encoder reduces trainable parameters from 50.119 to 38.298 million. Convolutions and attention still learn a map from byte sequences. The model is vocabulary-free in the limited sense of having no indexed text embedding matrix.

Among the two ten-epoch models without alignment, Byte trails Subword by 1.96 points in \mbox{DINOv2} target recall and 6.49 points in inverse recall. The latter interval is $[-8.03,-5.07]$ points for Byte minus Subword. Both Holm probabilities are 0.0066. In SigLIP the gap is only 0.8 points for targets but 6.9 for inverse actions. Holding an image fixed while changing the instruction exposes a difference largely hidden by target retrieval.

Early alignment coincides with a rise from 13.0\% to 15.1\% in \mbox{DINOv2} inverse retrieval and from 14.4\% to 19.0\% in SigLIP. The teacher shares the latter coordinates. PSTU-B and Byte have equal trainable counts but different schedules; there is no paired eight-epoch unaligned byte run. We therefore cannot attribute the entire difference to the teacher. Nor does a Holm probability of 0.5199 for the PSTU versus PSTU-B target contrast establish equivalence.

\begin{table*}[t]
\centering\small
\caption{Source results (\%). Left: \mbox{DINOv2} target retrieval in the full gallery, with an unweighted source mean. Right: instruction retrieval among 50 commands per held-out source, with a separate mean. MB: MagicBrush; K: Kubric-Edit; SS: Something-Something; WU: WhatsUp.}\label{tab:domain}
\begin{tabular*}{\textwidth}{@{\extracolsep{\fill}}lrrrrrrrrrr@{}}
\toprule
&\multicolumn{4}{c}{In-domain targets}&\multicolumn{6}{c}{Held-out commands}\\
\cmidrule(lr){2-5}\cmidrule(l){6-11}
Model & AG & MB & K & Macro & CLEVR & Emu-Global & EPIC & SS & WU & Macro\\
\midrule
Copy & 3.2 & 24.6 & 66.1 & 31.3 & 2.0 & 2.0 & 2.0 & 2.0 & 2.0 & 2.0\\
AG only & 3.9 & 3.6 & 1.1 & 2.9 & 1.0 & 2.7 & 2.7 & 1.3 & 0.7 & 1.7\\
PSTU & 2.4 & 17.9 & 56.0 & 25.4 & 2.7 & 6.7 & 6.0 & 7.3 & 18.7 & 8.3\\
PSTU-M & 2.0 & 17.0 & 51.2 & 23.4 & 2.0 & 4.0 & 7.3 & 10.0 & 22.7 & 9.2\\
PSTU-B & 2.4 & 17.9 & 54.5 & 24.9 & 4.0 & 2.7 & 0.7 & 1.3 & 0.0 & 1.7\\
Subword & 2.7 & 17.3 & 55.4 & 25.1 & 14.7 & 2.7 & 7.3 & 8.0 & 10.7 & 8.7\\
Byte & 2.2 & 17.1 & 52.2 & 23.9 & 2.0 & 0.7 & 2.0 & 1.3 & 0.0 & 1.2\\
\bottomrule
\end{tabular*}

\end{table*}
\fig{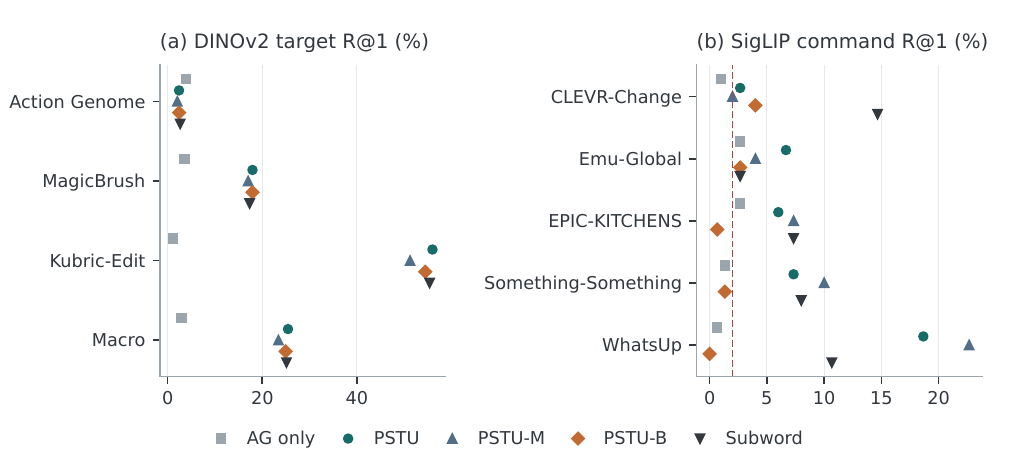}{Source-specific performance. The axes refer to different retrieval problems and use different scales. In (b) a prediction is compared with centered text features, not with photographs of the result. The dashed line denotes 2\% chance.}{fig:domain}

\subsection{Cross-domain transfer}
The test mixture favors Kubric-Edit by construction. Its 1,400 rows contribute more than half the pooled target score. PSTU retrieves 56.0\% of these targets but only 2.4\% on AG and 17.9\% on MagicBrush. Equal weighting gives 25.4\%, rather than the pooled 36.9\%. AG only reaches 3.9\% on AG. The paired comparison restricted to AG favors the specialist by 1.53 points before adjustment, but has Holm $p=0.3102$. There is no evidence here of a reliable AG benefit from mixed training.

The five AURORA-Bench sources absent from transition training are CLEVR-Change \citep{park2019change}, Emu-Global from Emu Edit \citep{sheynin2024emu}, EPIC-KITCHENS \citep{damen2018epic}, Something-Something \citep{goyal2017something} and WhatsUp \citep{kamath2023whatsup}. Each contributes 50 starting images and instructions. Within a source, let $e_j$ be the frozen text embedding and $\bar e$ its source mean. We rank commands by
\begin{equation}
 \unit(P_i-B_i)^\top \unit(e_j-\bar e)
\end{equation}
in SigLIP coordinates. The correct command is the one supplied to the predictor. This tests whether its representation remains legible in the decoded displacement, not whether the predicted visual outcome is correct. Copy ties all candidates and scores 2\%.

Table~\ref{tab:domain} and Figure~\ref{fig:domain} show marked dependence on the source. PSTU averages 8.3\% versus 1.7\% for AG only. WhatsUp contributes 18.7\% for PSTU but zero for PSTU-B. Subword reaches 14.7\% on CLEVR-Change, where PSTU reaches 2.7\%. PSTU-M has the highest mean among the seven tabulated systems, despite lower in-domain target retrieval than PSTU. A single additional correct answer changes a source score by two points per seed. We treat the source orderings as descriptive.

\subsection{Same-origin assignment and short rollouts}
PSTU scores 49.0\% on assignment and PSTU-B scores 52.7\%. The paired interval for PSTU minus Copy spans $-4.45$ to $+3.31$ points (Table~\ref{tab:tests}). A shuffled-instruction pass gives 48.1\% for PSTU. The comparisons do not support a claim of reliable branch discrimination. The 483 pairs arise from just 20 AG components and many share an endpoint row. Appendix~\ref{app:observed} shows one such group without invented instructions.

Open-loop evaluation starts from the first image and feeds each predicted state to the next instruction, retaining initial visual memory. At step three on 818 chains, mean decoded \mbox{DINOv2} cosine is 0.598 for PSTU, 0.611 for PSTU-B and 0.614 for Copy. The two-step cohort contains 936 chains and has a different starting similarity. We do not splice the two cohorts into one trajectory. Copy remains competitive at the final step. Persistent scene information is one possible explanation, though the measurements do not isolate its contribution.

\begin{table*}[t]
\centering\small
\caption{Selected paired \mbox{DINOv2} tests. Effects are first minus second in native units, with unadjusted 95\% component intervals. Target and Inverse denote R@1. AG subset compares PSTU with AG only on AG queries. Appendix~\ref{app:tests} reports the full family.}\label{tab:tests}
\begin{tabular*}{\textwidth}{@{\extracolsep{\fill}}llrrrrr@{}}
\toprule
Contrast & Measure & Estimate & Lower & Upper & Raw $p$ & Holm $p$\\
\midrule
PSTU vs Copy & Target & $-0.07485$ & $-0.09062$ & $-0.06070$ & $0.00010$ & $0.00660$\\
PSTU vs Copy & $\Delta_D$ & $0.04238$ & $0.03538$ & $0.04880$ & $0.00010$ & $0.00660$\\
PSTU vs Copy & MRR & $-0.07164$ & $-0.08460$ & $-0.05994$ & $0.00010$ & $0.00660$\\
PSTU vs Copy & Inverse & $0.05132$ & $0.03927$ & $0.06450$ & $0.00010$ & $0.00660$\\
PSTU vs Copy & Swap & $-0.01001$ & $-0.04454$ & $0.03314$ & $0.62064$ & $1.00000$\\
PSTU vs Rank-16 & Inverse & $-0.02493$ & $-0.03769$ & $-0.01249$ & $0.00030$ & $0.00840$\\
PSTU vs PSTU-B & Target & $0.00882$ & $0.00121$ & $0.01673$ & $0.02600$ & $0.51995$\\
PSTU vs PSTU-B & Inverse & $0.02576$ & $0.01309$ & $0.03892$ & $0.00010$ & $0.00660$\\
PSTU vs PSTU-M & Target & $0.03036$ & $0.02383$ & $0.03748$ & $0.00010$ & $0.00660$\\
Byte vs Subword & Target & $-0.01962$ & $-0.02881$ & $-0.01122$ & $0.00010$ & $0.00660$\\
Byte vs Subword & Inverse & $-0.06486$ & $-0.08026$ & $-0.05072$ & $0.00010$ & $0.00660$\\
Byte vs PQ & Target & $0.30445$ & $0.26606$ & $0.34461$ & $0.00010$ & $0.00660$\\
PSTU vs AG subset & Target & $-0.01533$ & $-0.02847$ & $-0.00538$ & $0.01410$ & $0.31017$\\
\bottomrule
\end{tabular*}

\end{table*}

\section{Discussion and Limitations}
The geometric result addresses a restricted decision: choose a distance along a given direction to maximize a dot product. Instance retrieval poses a different problem. Its decision boundaries depend on other images, and an affine readout followed by normalization need not preserve angles or the relative scale of blocks. Even an oracle step in the training space would have no general rank guarantee. Conversely, the failure to beat copying in \mbox{DINOv2} does not imply that the model ignores actions. An action-independent predictor would tie all eight inverse candidates.

The most direct missing experiment is a factorial comparison of shared and separate gates with the same state normalization, objectives and compute. The single-sphere controls also change normalization or the transition. Our corollary compares attainable scores for fixed directions, not the statistical cost of learning eight gates from finite data. A shared gate might generalize better. The fitted gates also receive no direct supervision for the conditional uncertainty derived in the appendix.

Neither frozen reference is independent of development. SigLIP supplies visual initialization, an anchor, text negatives and, for aligned bytes, a teacher. \mbox{DINOv2} enters selection but not the training losses. It requires a cross-model map from an image representation optimized elsewhere. A weak map can conceal useful information, while a strong map can preserve nuisance details that help identify an instance. Calibrating on training images avoids fitting to test outcomes, but does not resolve this ambiguity. A comparison with independently annotated state changes would address a different question from either readout.

Finally, a recorded future is one realization. Several instructions can describe a single transition, and the same sentence can lead to several outcomes. Randomizing tie order corrects exact score ties, not semantic ambiguity. The video and edit sources also differ in how often an image recurs. The component split limits direct leakage, but it cannot rule out overlap with foundation-model pretraining. We restrict our conclusions to the sampled transitions and the specified galleries.

\bibliographystyle{unsrtnat}
\begingroup
\small
\setlength{\bibsep}{4pt}
\raggedright
\bibliography{references}
\endgroup
\clearpage
\appendix
\section{Conditional step choice}\label{app:conditional}
Let $\mathcal I$ contain the information available before observing the future, including a measurable unit start $z$ and unit tangent $v$. The random unit target $g$ need not lie in the same hemisphere for every outcome. Define
\begin{align}
 C&=\E[z^\top g\mid\mathcal I],&
 B&=\E[v^\top g\mid\mathcal I].
\end{align}
These variables are bounded. Where a target tangent exists, $B=\E[\rho\sin\theta\mid\mathcal I]$; the inner-product definition also covers $g=\pm z$. For an $\mathcal I$-measurable angle $\alpha$ the conditional score is
\begin{equation}
 f(\alpha)=C\cos\alpha+B\sin\alpha .
\end{equation}
If $C=B=0$, every angle ties. Otherwise put $R=(C^2+B^2)^{1/2}$ and
\begin{equation}
 \alpha^\star_{\mathcal I}=\operatorname{atan2}(B,C).
\end{equation}
Then $f(\alpha)=R\cos(\alpha-\alpha^\star_{\mathcal I})$. The displayed angle is the maximizing phase modulo $2\pi$. On $[0,A]$ with $A<\pi/2$ we compare the endpoints and any representative of the maximizing phase in the interval. If $C>0$, this reduces to clipping the principal phase to $[0,A]$. For $C\leq0$ naive clipping can fail when the principal phase is negative. Comparing both endpoints avoids a branch-cut convention. Selecting the smallest maximizer resolves ties measurably. The tower property then gives optimality among all decisions based on $\mathcal I$.

This argument averages projected coordinates before taking the angle. Averaging the individual optimal angles would not in general give the same decision. In particular the numerator depends jointly on displacement and agreement. If large displacements occur precisely when directions are unreliable, treating the two factors as independent changes the solution. The blockwise comparison applies conditionally by using $(C_j,B_j)$ in place of $q_j$ whenever the phases are feasible.

\section{Scalar convergence analysis}
Assume $C>0$, $B\geq0$ and $0<A<\pi/2$. Hold the conditional moments and the proposed direction fixed. For minimizing $l=-f$ on $[0,A]$,
\begin{align}
 l'(\alpha)&=C\sin\alpha-B\cos\alpha,\\
 0<m=C\cos A&\leq l''(\alpha)=f(\alpha)\leq R .
\end{align}
Let $\alpha_0\in[0,A]$ and let $P_A$ project onto this interval. For step size $0<\eta<2/R$ consider
\begin{equation}
 \alpha_{t+1}=P_A(\alpha_t-\eta l'(\alpha_t)).
\end{equation}
The constrained minimizer $\hat\alpha$ is a fixed point: the derivative vanishes in the interior, is nonnegative at a minimizing left endpoint and nonpositive at a minimizing right endpoint. By nonexpansiveness of projection and the mean value theorem,
\begin{align}
 |\alpha_{t+1}-\hat\alpha|&\leq \kappa|\alpha_t-\hat\alpha|,\\
 \kappa&=\max\{|1-\eta m|,|1-\eta R|\}<1 .
\end{align}
Induction bounds the error by $\kappa^t|\alpha_0-\hat\alpha|$. This proves linear convergence of the projected scalar iteration, including a clipped optimum. The proof does not extend to simultaneous changes of the tangent, encoder or target. The derivative of the gate angle with respect to its logit tends to zero at saturation, so this scalar rate need not carry over to the implemented parameterization.

\section{Sampling and dependence}\label{app:split}
The training archive has 93 shards. We read zero-based indices 0 through 7, 13, 19, 25, 31, 37, 43, 50, 56, 62, 68, 74, 80 and 87 through 92. The audit records one unreadable row (373 in shard 88), 47,301 scanned rows and 1,527 distinct recorded video IDs. The separate benchmark file supplies 50 rows for each of eight sources; we report the five not used for transition training.

Images are converted to RGB and resized to $224\times224$ before digesting the pixel bytes. A second signature uses the low-frequency $8\times8$ coefficients of a discrete cosine transform of a $32\times32$ grayscale image. Before allocation we exclude components connected to the benchmark and those with an image within three signature bits of a benchmark image. After filling each partition we exclude remaining components within two bits of it. The purge counter is 1,192 rows; rows left over after quotas are separate from this count.

Assignment proceeds in order test, development, training. After shuffling with seed 17, the first pass prioritizes components by the number of nonempty path types among branches, two-edge chains and three-edge chains. A group is accepted only if its counts fit all remaining source quotas. A chain joins an endpoint to an identical next input and excludes repeated images within that chain. Different chains may overlap.

There are 1,484 test components. The largest three contain 89, 78 and 42 rows. Pair concentration is much stronger: the four largest contributors supply 175, 95, 56 and 40 of the 483 pairs, or 75.8\%. A component can supply many pairs because a start with $k$ different branches admits up to $k(k-1)/2$ comparisons. The bootstrap keeps these comparisons together; with only 20 contributing groups the tail probabilities remain approximate.

\onecolumn
\captionsetup{hypcap=false}
\renewcommand{\fig}[3]{\par\medskip\begingroup\centering
\includegraphics[width=6.75in]{figures/#1.pdf}\par
\captionof{figure}{#2}\label{#3}\par\endgroup\medskip}
\section{Development record}\label{app:dev}
\begin{table}[h]
\centering\small
\caption{Development results at seed 42. D and S denote the frozen references. Retrieval columns are percentages. Momentum is a control excluded from selection.}\label{tab:dev}
\begin{tabular*}{\textwidth}{@{\extracolsep{\fill}}lrrrrrl@{}}
\toprule
Configuration & $S$ & $\Delta_D$ & Target D & Target S & Inverse D & Eligible\\
\midrule
Copy & --- & 0.0000 & 44.5 & 60.1 & 12.5 & ---\\
Momentum & 0.2563 & 0.0047 & 40.8 & 60.2 & 14.4 & no\\
Single sphere & 0.3099 & 0.0269 & 41.8 & 60.7 & 12.8 & no\\
Rank-16 & 0.2246 & 0.0265 & 42.4 & 59.8 & 14.3 & no\\
Online pairs & 0.3103 & 0.0259 & 42.8 & 60.4 & 13.6 & no\\
Bidirectional & 0.3147 & 0.0238 & 41.6 & 59.8 & 13.0 & no\\
Blockwise & 0.3652 & 0.0218 & 43.8 & 60.4 & 15.6 & no\\
Byte input & 0.3156 & 0.0239 & 39.2 & 59.3 & 11.0 & no\\
PSTU & 0.3627 & 0.0229 & 44.2 & 60.6 & 14.5 & yes\\
\bottomrule
\end{tabular*}

\end{table}
\fig{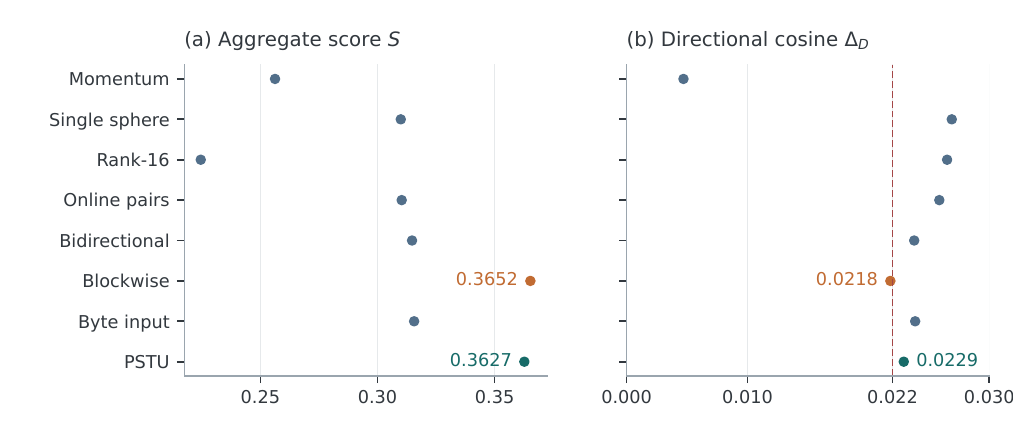}{Development score and one eligibility condition. The vertical line marks 0.022, not a fitted boundary. Blockwise lies just below it; the combined configuration clears it.}{fig:dev}
In AG, MagicBrush and Kubric-Edit order, the subsets contain 1,167, 1,167 and 1,166 training rows and 267, 267 and 266 development rows. Eight epochs give 224 updates; Byte input uses twelve epochs (336 updates) and Copy none. Target retention increases from 0.96 to 0.995. The selection rule compares eligibility first, then $S$, then the earlier configuration on exact ties. The mechanism pool contains Single sphere, Rank-16 and Online pairs. The interface pool contains Bidirectional and Blockwise. Byte input also participates in the single-configuration comparison.

For a nonnegative spectrum $\lambda$ define normalized effective rank as $\exp(-\sum p_i\log p_i)/d$ for $p_i=\lambda_i/\sum\lambda_i$ and spectrum length $d$, with zero for an all-zero spectrum. The thresholds are 0.50 for centered online target singular values and 0.12 for prediction covariance eigenvalues. The two spectra weight small directions differently.

Other requirements are $G_D>0.52$, online latent target improvement over the start on more than half the examples, and $\Delta_D>0.022$. \mbox{DINOv2} target recall must be within 0.008 of Copy or better, or SigLIP target recall must beat Copy. The mean cosine distance between predictions under true and cyclically shifted actions must reach 0.002. \mbox{DINOv2} inverse recall must exceed 0.135 and the larger of the two inverse recalls must reach 0.145. The tests use unrounded values.

Table~\ref{tab:dev} and Figure~\ref{fig:dev} show why maximizing $S$ alone would choose differently. Blockwise scores 0.36525 with $\Delta_D=0.02182$. PSTU scores 0.36267 with $\Delta_D=0.02293$ and meets the inclusive inverse criterion at $I_D=0.145$. The margin is small and selection uses one seed. We cannot infer that this ordering is stable under resampling the development set.

\clearpage
\section{Observed outcomes and rollouts}\label{app:observed}
\small
\fig{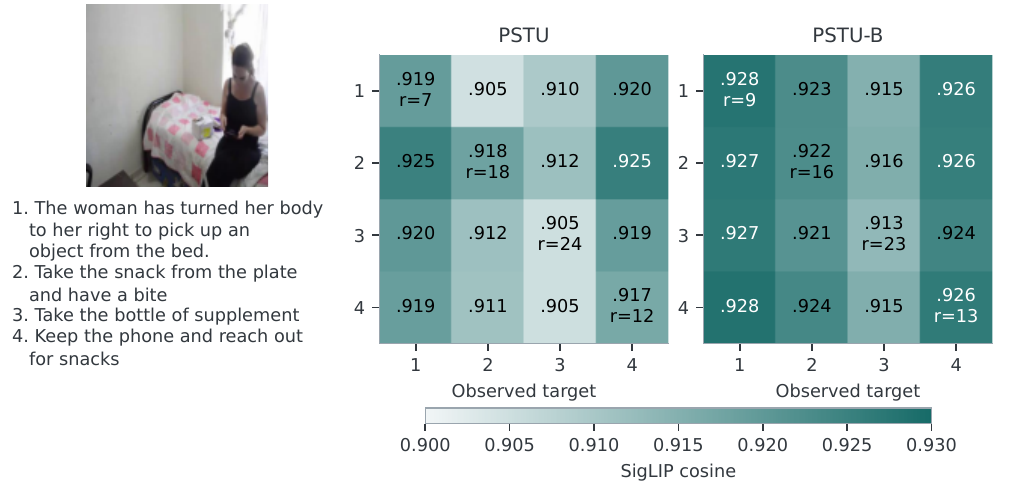}{Component 209, test rows 53, 59, 71 and 73, in that order. Each row uses an observed instruction; columns are distinct observed targets. Cells show seed-17 SigLIP cosine to three decimals. Diagonal annotations give ranks in the larger deduplicated AG gallery, not ranks within the four columns.}{fig:observed}
\fig{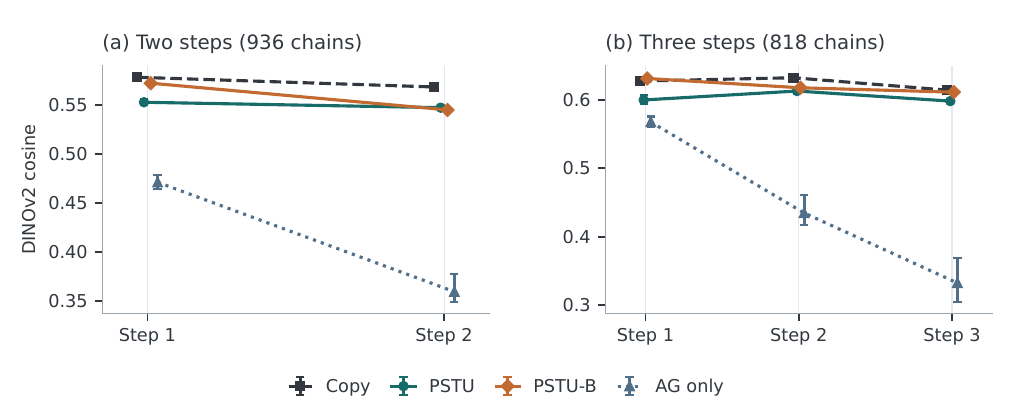}{Open-loop decoded cosine to the observed endpoint at each step. Bars span the minimum and maximum seed means, not a confidence interval over chains. Copy has one run. Horizontal offsets separate markers.}{fig:roll}
Figure~\ref{fig:observed} uses a shared initial frame selected by an automated indoor similarity criterion. We reloaded seed-17 bfloat16 checkpoints and refit readouts for this illustration rather than slicing main-table logits. All four instructions are taken from the recorded rows. The first PSTU prediction scores 0.919 against its own target and 0.920 against the fourth. Such close scores make it difficult to read assignment quality from absolute cosine. Deduplication for this illustration differs from the main retrieval protocol and its ranks are not pooled into Table~\ref{tab:main}.

Figure~\ref{fig:roll} shows four selected systems with fixed initial memory, not a ranking of all controls. PSTU returns the incoming memory unchanged, so feeding its returned memory back would give the same trajectory. The two paths through the evaluator are not independent runs. The vertical ranges show variation across fitted predictors conditional on the observed chains. In particular, a narrow range does not imply low sampling uncertainty over new videos.

\renewcommand{\topfraction}{.99}
\renewcommand{\textfraction}{.01}
\setlength{\textfloatsep}{8pt}
\clearpage
\normalsize
\begin{table}[t]
\section{All paired comparisons}\label{app:tests}
\small
Each effect is first minus second in native units. Target and Inverse denote top-one credit, Swap assignment accuracy. AG subset compares PSTU with AG only on AG queries. We test 13 contrasts on five measures plus the AG subset. For ordered raw probabilities $p_{(j)}$, the adjusted value at position $i$ is $\max_{j\le i}\min(1,(67-j)p_{(j)})$. Rounding follows adjustment.
\par
\centering\small
\caption{Paired component bootstrap, rows 1--35. Limits are marginal 95\% intervals.}
\renewcommand{\arraystretch}{1.15}\begin{tabular*}{\textwidth}{@{\extracolsep{\fill}}llrrrrr@{}}
\toprule
Contrast & Measure & Estimate & Lower & Upper & Raw $p$ & Holm $p$\\
\midrule
PSTU vs Copy & Target & $-0.07485$ & $-0.09062$ & $-0.06070$ & $0.00010$ & $0.00660$\\
PSTU vs Copy & $\Delta_D$ & $0.04238$ & $0.03538$ & $0.04880$ & $0.00010$ & $0.00660$\\
PSTU vs Copy & MRR & $-0.07164$ & $-0.08460$ & $-0.05994$ & $0.00010$ & $0.00660$\\
PSTU vs Copy & Inverse & $0.05132$ & $0.03927$ & $0.06450$ & $0.00010$ & $0.00660$\\
PSTU vs Copy & Swap & $-0.01001$ & $-0.04454$ & $0.03314$ & $0.62064$ & $1.00000$\\
PSTU vs Momentum & Target & $-0.01767$ & $-0.03116$ & $-0.00448$ & $0.01050$ & $0.25197$\\
PSTU vs Momentum & $\Delta_D$ & $0.01456$ & $0.00928$ & $0.01911$ & $0.00010$ & $0.00660$\\
PSTU vs Momentum & MRR & $-0.01779$ & $-0.02923$ & $-0.00664$ & $0.00210$ & $0.05669$\\
PSTU vs Momentum & Inverse & $0.04625$ & $0.03331$ & $0.05995$ & $0.00010$ & $0.00660$\\
PSTU vs Momentum & Swap & $0.00207$ & $-0.04864$ & $0.05199$ & $0.93761$ & $1.00000$\\
PSTU vs Fixed enc. & Target & $-0.04713$ & $-0.05956$ & $-0.03618$ & $0.00010$ & $0.00660$\\
PSTU vs Fixed enc. & $\Delta_D$ & $-0.01194$ & $-0.01558$ & $-0.00832$ & $0.00010$ & $0.00660$\\
PSTU vs Fixed enc. & MRR & $-0.04486$ & $-0.05482$ & $-0.03606$ & $0.00010$ & $0.00660$\\
PSTU vs Fixed enc. & Inverse & $0.03090$ & $0.01751$ & $0.04486$ & $0.00010$ & $0.00660$\\
PSTU vs Fixed enc. & Swap & $-0.02622$ & $-0.06436$ & $0.01424$ & $0.18428$ & $1.00000$\\
PSTU vs Sigmoid & Target & $-0.05378$ & $-0.06952$ & $-0.03912$ & $0.00010$ & $0.00660$\\
PSTU vs Sigmoid & $\Delta_D$ & $0.02977$ & $0.02215$ & $0.03676$ & $0.00010$ & $0.00660$\\
PSTU vs Sigmoid & MRR & $-0.03354$ & $-0.04667$ & $-0.02088$ & $0.00010$ & $0.00660$\\
PSTU vs Sigmoid & Inverse & $0.06069$ & $0.04600$ & $0.07636$ & $0.00010$ & $0.00660$\\
PSTU vs Sigmoid & Swap & $-0.03865$ & $-0.07207$ & $0.01493$ & $0.07509$ & $1.00000$\\
PSTU vs Rank-16 & Target & $-0.03543$ & $-0.04578$ & $-0.02607$ & $0.00010$ & $0.00660$\\
PSTU vs Rank-16 & $\Delta_D$ & $0.00106$ & $-0.00154$ & $0.00387$ & $0.44096$ & $1.00000$\\
PSTU vs Rank-16 & MRR & $-0.03201$ & $-0.04022$ & $-0.02456$ & $0.00010$ & $0.00660$\\
PSTU vs Rank-16 & Inverse & $-0.02493$ & $-0.03769$ & $-0.01249$ & $0.00030$ & $0.00840$\\
PSTU vs Rank-16 & Swap & $0.02070$ & $-0.00632$ & $0.05504$ & $0.15798$ & $1.00000$\\
PSTU vs PSTU-B & Target & $0.00882$ & $0.00121$ & $0.01673$ & $0.02600$ & $0.51995$\\
PSTU vs PSTU-B & $\Delta_D$ & $0.00390$ & $0.00138$ & $0.00648$ & $0.00300$ & $0.07799$\\
PSTU vs PSTU-B & MRR & $0.00696$ & $0.00186$ & $0.01238$ & $0.01060$ & $0.25197$\\
PSTU vs PSTU-B & Inverse & $0.02576$ & $0.01309$ & $0.03892$ & $0.00010$ & $0.00660$\\
PSTU vs PSTU-B & Swap & $-0.03727$ & $-0.08210$ & $0.04403$ & $0.21468$ & $1.00000$\\
PSTU vs Byte & Target & $0.02382$ & $0.01479$ & $0.03354$ & $0.00010$ & $0.00660$\\
PSTU vs Byte & $\Delta_D$ & $0.02005$ & $0.01638$ & $0.02393$ & $0.00010$ & $0.00660$\\
PSTU vs Byte & MRR & $0.02478$ & $0.01779$ & $0.03227$ & $0.00010$ & $0.00660$\\
PSTU vs Byte & Inverse & $0.04604$ & $0.03302$ & $0.05987$ & $0.00010$ & $0.00660$\\
PSTU vs Byte & Swap & $0.00552$ & $-0.04444$ & $0.06952$ & $0.86631$ & $1.00000$\\
\bottomrule
\end{tabular*}

\end{table}
\null
\clearpage
\begin{table}[t]
\centering\small
\caption{Paired component bootstrap, rows 36--66. The Holm family includes the preceding 35 rows.}
\renewcommand{\arraystretch}{1.15}\begin{tabular*}{\textwidth}{@{\extracolsep{\fill}}llrrrrr@{}}
\toprule
Contrast & Measure & Estimate & Lower & Upper & Raw $p$ & Holm $p$\\
\midrule
PSTU vs Subword & Target & $0.00420$ & $-0.00365$ & $0.01209$ & $0.29697$ & $1.00000$\\
PSTU vs Subword & $\Delta_D$ & $-0.00749$ & $-0.01000$ & $-0.00502$ & $0.00010$ & $0.00660$\\
PSTU vs Subword & MRR & $0.00610$ & $0.00064$ & $0.01183$ & $0.03080$ & $0.58514$\\
PSTU vs Subword & Inverse & $-0.01882$ & $-0.03203$ & $-0.00586$ & $0.00510$ & $0.12749$\\
PSTU vs Subword & Swap & $-0.04003$ & $-0.10480$ & $0.01265$ & $0.14439$ & $1.00000$\\
PSTU vs PQ & Target & $0.32828$ & $0.28636$ & $0.37161$ & $0.00010$ & $0.00660$\\
PSTU vs PQ & $\Delta_D$ & $0.01497$ & $0.00911$ & $0.02059$ & $0.00010$ & $0.00660$\\
PSTU vs PQ & MRR & $0.37883$ & $0.33343$ & $0.42434$ & $0.00010$ & $0.00660$\\
PSTU vs PQ & Inverse & $0.05453$ & $0.04211$ & $0.06811$ & $0.00010$ & $0.00660$\\
PSTU vs PQ & Swap & $-0.01311$ & $-0.04870$ & $0.02881$ & $0.51015$ & $1.00000$\\
PSTU vs AG only & Target & $0.34667$ & $0.30124$ & $0.39343$ & $0.00010$ & $0.00660$\\
PSTU vs AG only & $\Delta_D$ & $0.03683$ & $0.02878$ & $0.04489$ & $0.00010$ & $0.00660$\\
PSTU vs AG only & MRR & $0.43049$ & $0.37488$ & $0.48806$ & $0.00010$ & $0.00660$\\
PSTU vs AG only & Inverse & $0.06444$ & $0.04775$ & $0.08219$ & $0.00010$ & $0.00660$\\
PSTU vs AG only & Swap & $0.00621$ & $-0.03760$ & $0.03943$ & $0.67913$ & $1.00000$\\
PSTU vs PSTU-M & Target & $0.03036$ & $0.02383$ & $0.03748$ & $0.00010$ & $0.00660$\\
PSTU vs PSTU-M & $\Delta_D$ & $0.00104$ & $-0.00005$ & $0.00220$ & $0.06969$ & $1.00000$\\
PSTU vs PSTU-M & MRR & $0.02928$ & $0.02454$ & $0.03447$ & $0.00010$ & $0.00660$\\
PSTU vs PSTU-M & Inverse & $0.00562$ & $-0.00399$ & $0.01568$ & $0.26067$ & $1.00000$\\
PSTU vs PSTU-M & Swap & $0.01035$ & $-0.03068$ & $0.06329$ & $0.71783$ & $1.00000$\\
Byte vs Subword & Target & $-0.01962$ & $-0.02881$ & $-0.01122$ & $0.00010$ & $0.00660$\\
Byte vs Subword & $\Delta_D$ & $-0.02754$ & $-0.03167$ & $-0.02376$ & $0.00010$ & $0.00660$\\
Byte vs Subword & MRR & $-0.01868$ & $-0.02518$ & $-0.01270$ & $0.00010$ & $0.00660$\\
Byte vs Subword & Inverse & $-0.06486$ & $-0.08026$ & $-0.05072$ & $0.00010$ & $0.00660$\\
Byte vs Subword & Swap & $-0.04555$ & $-0.14483$ & $0.01460$ & $0.29267$ & $1.00000$\\
Byte vs PQ & Target & $0.30445$ & $0.26606$ & $0.34461$ & $0.00010$ & $0.00660$\\
Byte vs PQ & $\Delta_D$ & $-0.00508$ & $-0.00946$ & $-0.00104$ & $0.01660$ & $0.34857$\\
Byte vs PQ & MRR & $0.35405$ & $0.31214$ & $0.39633$ & $0.00010$ & $0.00660$\\
Byte vs PQ & Inverse & $0.00849$ & $-0.00014$ & $0.01760$ & $0.06069$ & $1.00000$\\
Byte vs PQ & Swap & $-0.01863$ & $-0.05852$ & $0.02049$ & $0.33037$ & $1.00000$\\
PSTU vs AG subset & Target & $-0.01533$ & $-0.02847$ & $-0.00538$ & $0.01410$ & $0.31017$\\
\bottomrule
\end{tabular*}

\end{table}
\null
\end{document}